\documentclass[lettersize,journal]{IEEEtran}
\usepackage{amsmath,amsfonts}

\usepackage{algpseudocode}
\usepackage{algorithm}
\usepackage{array}
\usepackage{textcomp}
\usepackage{subcaption}
\usepackage{placeins}
\usepackage{stfloats}
\usepackage{url}
\usepackage{verbatim}
\usepackage{graphicx}
\usepackage{cite}
\begin{document}

\title{Recoverability-Constrained Reach-Avoid Reinforcement Learning (R3L)}

\author{George Nehma, Madhur Tiwari}

\markboth{Journal of \LaTeX\ Class Files,~Vol.~14, No.~8, August~2021}%
{Shell \MakeLowercase{\textit{et al.}}: A Sample Article Using IEEEtran.cls for IEEE Journals}

\IEEEpubid{0000--0000/00\$00.00~\copyright~2021 IEEE}

\maketitle

\begin{abstract}
Reinforcement learning (RL) control systems have experienced tremendous success in application and problem complexity in the last few years, as such safe RL is an integral part of moving these control systems further toward real-time, trusted deployment. A state-of-the-art method for achieving trusted and theoretically guaranteed safety is Hamilton-Jacobi reachability analysis. Its application within reach-avoid (RA) games have enabled RL agents to learn recoverable sets from which the agent is able to both avoid unsafe regions, and reach the desired target region, a higher, global level of safety. RA safety however, is not immune to the unfavorable tradeoff between performance and safety as the policy behavior cannot be strictly enforced during training, like reward-based RL does. We propose to alleviate this issue by coupling constrained RL (CRL) and Hamilton-Jacobi RA safety to develop Recoverability-Constrained Reach-Avoid RL (R3L). R3L retains the high performance control of traditional RL whilst remaining within the learned recoverable set, all without the need for safety filtering. We demonstrate the ability of R3L to learn and execute a near-optimal control policy whilst reliably maintaining the superior, state space-wise notion of reach-avoid safety. R3L also takes advantage of a two-stage learning process to enhance the accuracy and efficiency of constraint satisfaction within the constrained problem. In the evaluation simulations, R3L is able to robustly achieve a success rate of 98.86\% under an adversary capable of disturbances up to 20\% of the maximum control authority. Furthermore, the two-stage learning procedure means that the safety value function learned in stage one is decoupled from the controller and hence, we can utilize the safety value function as a constraint within any controller design not just specifically RL. 
\end{abstract}


\section{Introduction}  

Deep reinforcement learning (DRL) is a powerful tool because of its robust ability to learn near-optimal policies capable of flying drones at or above champion level racers \cite{Kaufmann2023-ab}, handle raw sensor inputs directly whilst guiding a lunar lander to a precise and soft landing \cite{Nehma2026-zm, Black2025-oj} and attain high levels of success in high-dimensional, complicated environments such as completing the Minecraft video game from scratch \cite{Hafner2025-pc}. But the most intriguing application of DRL is in end-to-end (E2E) systems, a feature that traditional controllers tend to struggle with. Operating within the E2E regime allows the policy to inherently capture characteristics and dynamics that are extremely difficult to model mathematically, such as learning that holding a bag of candy upside down would lead to spillage \cite{Nakamura2025-yl}. This means that via enough coverage in training, any range of constraints, including non-mathematically representable constraints, can be accounted for. 

Hence, with the current state of research on learned autonomous robotic control systems capable of these highly complex and precise tasks \cite{Hafner2025-kh, Kim2024-rz, Cheng2024-wo}, traditional control systems would seem to be obsolete. However, despite the capabilities of these deep learning based controllers, traditional control systems still dominate the majority of safety critical domain because of their analytical and provable nature. As the capabilities of learning-based controllers such as reinforcement and imitation learning improve, so too does the need to be able to guarantee their safe and reliable operation in order to fully realize their potential in real-world safety critical domains.

Many existing approaches works within DRL treat safety and performance as two ends of the control system see-saw. Prioritizing performance can come at the expense of safety, while an excessive emphasis on safety can impose conservatism that unnecessarily limits the controller's achievable performance. The primary reason safety within RL is still an open problem is the difficulty in formulating provable safety guarantees. A number of works have researched methods to incorporate safety within the RL framework, such as Control Barrier Functions (CBFs) \cite{Ames2019-nb}, constrained Reinforcement Learning (CRL) \cite{Achiam2017-qo}, safety filters \cite{Wabersich2021-ag}, robust RL \cite{Cui2025-cc} and Hamilton-Jacobi reachability analysis (HJR) \cite{Ganai2024-sh}. The latter of which, reformulates the traditional Bellman equation into the Hamilton-Jacobi-Bellman equation to learn a safety value function used by the policy to determine its next action. Since the formulation is theoretically formulated in safety, analytical solutions are guaranteed to provide this level of safety \cite{Fisac2015-ed, Evans1984-ue}. Unfortunately, analytically solutions are only tractable for a simple dynamical problems, thus the incorporation this method with RL has shown to be a promising method to bridge the gap between RL performance and traditional control system safety.

Other popular safety formulations include CBFs or safety filters, which as the name suggests, filter a nominal task-driven controller by querying each action and determining if it is safe or not \cite{Emam2025-zz}. If the task-driven control is deemed to be unsafe then the filter attempts to find the closest control that preserves the safety of the system. In CBF's this is performed through a quadratic programming solver \cite{Ames2019-nb}, or in the case of safety filters, often a least-restrictive switching method is implemented \cite{Wabersich2021-ag}. The primary issue with methods such as these is, that if a solution does not exist, then the system is doomed to fail regardless of the filters action, or the switching between the the task-driven policy and safety filter can lead to out-of-distribution state-action pairs that the trained policy is unable to handle \cite{Nakamura2025-lp}. The task-driven aspect however, gives these controllers high performance capabilities, which is desirable for non-safety filter methods.

HJR is a well studied method with formal, theoretical guarantees for safety when a solution can be analytically computed for general nonlinear dynamical systems \cite{Lygeros2004-wa, Mitchell2005-af}. In HJR, safety is characterized by the system's Backwards Reachable Tube (BRT) which is obtained via the sub-zero level solution of the value function. This value function is attained through the solution of the Hamilton-Jacobi partial differential equation (PDE). Analytical methods solve the PDE using grid-based methods \cite{Fisac2015-ed} on low-dimensional problems (up to 4-5 states \cite{Hsu*2021-yz}). Beyond this, analytical solutions become intractable, and although there are non-learning based methods which can approximate the solution of the PDE at higher dimensions\cite{Dolgov2019-iq}, for modern, complex problems with a large number of states and observations, learning based methods such as DRL are required. The work of \cite{Fisac2019-zq} demonstrated how the HJ variational inequality, which holds the PDE solution for the value function, could be transformed into a time-discounted, fixed-point Bellman equation with a contraction mapping so that the value function could be learned via gradient descent in DRL. 

The HJR method was expanded to account not only for safety but also the success of the task, in the reach-avoid (RA) problem \cite{Evans1984-ue}. Whilst the set of states that kept the system safe for the remainder of the trajectory were defined by the sub-zero level set of the safety value function, an analogous target value function was formed to represent the set of states from which success is achievable. By combining both the safety value function and target value function into the reach-avoid value function, one could simultaneously solve both problems and determine the recoverable set of states \cite{Fisac2015-ed}, the states from which the system is able to remain safe for all future time until it reaches the desired goal. 

Although reach-avoid analysis establishes this notion of recoverability, it leaves a fundamental question unanswered: how can a controller exploit this knowledge to maximize performance without compromising its ability to remain safe and reach the target? While it may be possible to explicitly define extreme state values as unsafe, for example, enforcing the vehicle to point in a particular direction during travel, this is not a component of safety nor target reaching. Hence, we propose to use the learned RA value function as a global constraint to the solution of a reward-based RL problem, to unify the high performance of DRL methods and the recoverability provided by RA under one encompassing controller. To achieve this, we utilize the field of constrained RL (CRL). CRL is a well-developed field of RL, in which many works are able to guarantee zero training-time violations \cite{Luo2021-iz} and zero test-time violations \cite{Zhao2022-nw}, hence demonstrating that using the reach-avoid value function as a constraint will result in a policy that never violates the value function, and keeps the system within the set of recoverable states for all time. 

Constrained RL has been extensively utilized to address the safety of RL algorithms, thereby resulting in several research directions that provide guarantees in expectation as well as probabilistically \cite{Chow2015-ni}. The most widespread method of constraint satisfaction within the RL formulation is through Lagrangian relaxation \cite{Everett1963-gy}, which transforms the constrained RL problem into an unconstrained one, via the use of a cost function \cite{Tessler2018-hw}. Reachability Constrained Reinforcement Learning (RCRL) \cite{Yu2022-gr} is a state of the art safety RL algorithm that exhibits a number of similar properties to our proposed method. RCRL constrains a performance RL policy on a learned HJ safety reachability critic, that guarantees persistent safety of the system, whilst satisfaction of our critic guarantees both persistent safety as well as the ability to reach the target. This difference eliminates the possibility of state-action trajectories that remain in an endless safe loop rather than making progress toward the goal. By considering only safety, it is possible to end up in a basin where the state-action pairs satisfy the value function constraint, but are physically unable to make progress toward the goal. In this situation it is imperative that a reach-avoid value function be utilized to correctly defined these states as irrecoverable. This benefit is coupled with the fact that our method also learns a worst-case adversary that is trained to apply the maximal, most detrimental disturbance to the system, enhancing robustness and addressing the potential Sim-to-Real gap.

We define the contributions of this work as the following:
\begin{itemize}
    \item We develop a performance based Soft-Actor Critic  (SAC) reinforcement learning controller that is constrained via Lagrangian relaxation to the set of recoverable states defined by a pretrained reach-avoid Q-value function. 
    \item We establish a more accurate procedure for constraint satisfaction in the learning process by utilizing the pretrained RA Q-value function and policy. Conditioned on the accuracy of the RA Q-value function we enforce the constraint satisfaction on a subset of the fixed distribution, reducing unnecessary penalization. 
    \item The SAC controller is trained against the worst-case adversary for learning both the RA Q-value function and the performance based constrained agent. This adversary enables the agent to be robust to noise in the system, modeling errors and improve the performance in the Sim-to-Real adaption of the controller. 
    
\end{itemize}

\section{Theory}

\subsection{Problem Setup} \label{setup}

Consider a nonlinear, continuous-time dynamical system with state $\mathbf{s}_t\in\mathcal{S}\subset\mathbb{R}^n$, control input $\mathbf{u}_t\in\mathcal{U}\subset\mathbb{R}^m$ and disturbance $\mathbf{d}_t\in\mathcal{D}\subset\mathbb{R}^m$ at time $t$, which evolves according to the ordinary differential equation (ODE) 

\begin{equation} \label{eq: dynamics}
    \frac{d}{dt}\mathbf{s}_t=f(\mathbf{s}_t,\mathbf{u}_t, \mathbf{d}_t),
\end{equation}

where $f$ is the bounded and Lipschitz function that describes the evolution of the system states in the state space. We also assume that $\mathcal{U}, \mathcal{D}$ are compact, such that under these assumptions the state trajectories $\xi$ are well-defined and continuous for all measurable control inputs. We denote $\xi^{\mathbf{u,d}}_\mathbf{s}(\cdot)$ as the time trajectory starting at state $\mathbf{s}$ under control input $\mathbf{u}$ and disturbance $\mathbf{d}$.

In order to solve the control problem in the context of DRL, the problem is reformulated as a Markov Decision Process (MDP) \cite{Altman2021-hn} in an unknown environment. The simulated MDP is described by the tuple $\mathcal{M}=\langle\mathcal{S},\mathcal{A},\mathcal{R},\mathcal{P},\rho,\gamma\rangle$ where $\mathcal{S}$ is the system state, $\mathcal{A}$ is the control input, $\mathcal{P}$ is the unknown transition kernel, analogous to $f$, $\mathcal{R}$ is the reward function, $\rho\in\mathcal{S}$ is the initial state distribution and $\gamma\in(0,1)$ is the discount factor. A parameterized policy $\pi_\theta(a_t\mid s_t)$ represents the probability of taking action $\mathbf{a}_t$\footnote{We use the terms action $a$ and control input $u$ interchangeably, to reflect the terminology commonly adopted in reinforcement learning and control theory, respectively.} from state $\mathbf{s}_t$, where $\theta$ are the learnable parameters of the fully-connected Deep Neural Network (DNN). 

The objective of a standard DRL formulation is to optimally learn the parameters of the policy that maximize the expected return of the objective function

\begin{equation} \label{eq: DRL_objective}
    \mathcal{J}^{\mathbf{u,d}}(s,t)=\mathbb{E}_{s_t,a_t\sim\pi(a_t\mid s_t)}\sum_t[\gamma^tr(s_t,a_t)].
\end{equation}

Using the definition of the value function as the future return from a given state that satisfies the standard Bellman equation formulation,

\begin{equation} \label{eq: DRL_reward}
    V^\pi(s,t)=r(s_t,\pi(s_t))+ \gamma\mathbb{E}_{s'\sim\mathcal{P}}[V^\pi(s_t')].
\end{equation}

we can see that $\mathcal{J}^{\mathbf{u,d}}(s,t)=\mathbb{E}_{s\sim \rho}[V^\pi(s,t)]$.

Although useful for allowing for optimization via the reward function to shape the behavior of the policy, the expectation can fatally mask failures and unsafe states thus making this formulation unsatisfactory for safety guarantees. To alleviate this problem, the formulation of Hamilton-Jacobi Reach-Avoid operates over a set of worst-case maximum and minimum values in the trajectory to guarantee that no violation is masked. 

\subsection{Reach-avoid Safety Formulation} \label{RA}

The Reach-Avoid problem has two, dual objectives which it solves simultaneously. The first is to maintain persistent safety of the system for the entire trajectory $\xi^{\mathbf{u,d}}_\mathbf{s}(\cdot)$ whilst the second is to ensure that it is possible to reach the target region (usually the termination of the episode). These two objectives are formulated as dual HJ reachability problems which can be solved concurrently, leading to one coupled solution \cite{Hsu*2021-yz}. As this is an optimal control problem, we utilize the notion of a payoff function\cite{Fisac2019-zq}, built through the combination of two margin functions, one for safety and one for the target. 

Given user-defined failure and target sets \(\mathcal{F}\) and \(\mathcal{T}\), respectively (which is often a signed-distance function for obstacle avoidance for example), we define the safety and target margin functions \(g(s)\) and \(\ell(s)\), respectively as:

\begin{equation} \label{eq: g_x}
    g(s)>0 \Longleftrightarrow s\in\mathcal{F}
\end{equation}

\begin{equation} \label{eq: l_x}
    \ell(s)\le 0 \Longleftrightarrow s\in\mathcal{T}
\end{equation}

Since both HJ reachability problems are dual, and we require only one value function solution to encompass both, we design the margin functions to have negative values correspond to the desired behavior. Hence, we can define the RA recoverable set as:

\begin{equation} \label{eq: RA_set}
    \begin{aligned}
        \mathcal{RA}(\mathcal{T;F}):= \{\mathbf{s}\in\mathcal{S}\:|\:\exists \:\mathbf{u}\in\mathbb{U}, \\\forall\mathbf{d}\in\mathbb{D},\tau\ge t_0,\xi^{\mathbf{u,d}}_s(\tau)\in\mathcal{T}, \land \: \forall \kappa\in[t_0,\tau],\\ \xi^{\mathbf{u,d}}_s(\kappa)\notin\mathcal{F}\}
    \end{aligned}
\end{equation}

From the definition of the recoverable set, we note that at each time \(\tau\), the state is included in the recoverable set, if and only if it is within the target set, and for all time before that, has stayed outside of the failure set. Mathematically, this is represented by the payoff function \(\mathcal{V}\), of a trajectory in discrete-time, defined as:

\begin{equation}
    \begin{aligned} \label{eq: running_cost}
        \mathcal{V}^\mathbf{u,d}(s,t)=\displaystyle\min_{\tau\in\{t,t+\Delta t,...\}}\max\bigg\{\ell\Big(\xi^{\mathbf{u,d}}_s(\tau)\Big),\\ \displaystyle\max_{\kappa\in\{t,...,\tau\}}g\Big(\xi^{\mathbf{u,d}}_s(\kappa)\Big)\bigg\} 
    \end{aligned}
\end{equation}

Since both \(g\) and \(\ell\) are defined as non-violating when their value is negative, the inner and outer \(\text{max}\) ensure that the payoff function always captures the worst case violation for the trajectory. However, because we are only concerned with if there is at least one admissible trajectory to reach the target safely, we optimize the \emph{minimum} over time to find the earliest time (if it exists) where both conditions are met. 

The goal of control policy in the optimal control problem is therefore to minimize the payoff function \(\mathcal{V}\). While to improve robustness, we introduce a learned adversary who's objective is to oppose control policy by maximizing the payoff function \cite{Li2023-ae}. Hence, this leads to the definition of the RA safety value function \(V\),

\begin{equation}
    \begin{aligned} \label{eq: value_func}
        V(s)=\displaystyle\inf_{\mathbf{u}\in\mathbb{U}}\displaystyle\sup_{\mathbf{d}\in\mathbb{D}}\displaystyle\min_{\tau\in\{t,t+\Delta t,...\}}\\\max\bigg\{\ell\Big(\xi^{\mathbf{u,d}}_s(\tau)\Big),\displaystyle\max_{\kappa\in\{t,...,\tau\}}g\Big(\xi^{\mathbf{u,d}}_s(\kappa)\Big)\bigg\}.
    \end{aligned}
\end{equation}

In order to solve the optimal control problem and find the value function, we apply the technique of dynamic programming, following \cite{Hsu*2021-yz} to develop the Reach Avoid Bellman Equation (RABE):

\begin{equation} \label{eq: RABE}
    V(s,t)=\max\Bigg\{g(s),\min\bigg\{\ell(s),\displaystyle\inf_{u\in\mathbb{U}}\displaystyle\sup_{d\in\mathbb{D}}V\Big(s_+,t_+\Big)\bigg\}\Bigg\}
\end{equation}

The solution to Equation \ref{eq: RABE} requires solving a PDE, leaving analytical solutions tractable only for a small number of dimensions. However, to make use of this formulation in any real world system with higher dimensions DRL is needed, but the non-contractive nature of Equation \ref{eq: RABE} makes learning through RL intractable. Hence, \cite{} introduce the concept of episode continuation. Specifically that at every time step, with probability $1-\gamma$, where $\gamma\in[0,1)$, the episode terminates and there is probability $\gamma$, the episode continues until the next time step. Applying this to Equation \ref{eq: RABE} and considering the infinite-time case where the value function no longer changes in finite time, results in the Discounted Reach Avoid Bellman Equation (DRABE) \cite{Hsu*2021-yz},

\begin{equation}
    \begin{aligned} \label{eq: DRABE}
        V_{\gamma}(s)=(1-\gamma)\max\Big\{\ell(s),g(s)\Big\}+\gamma\max\Bigg\{g(s),\\\min\bigg\{\ell(s),\displaystyle\min_{u\in\mathbb{U}}\displaystyle\max_{d\in\mathbb{D}}V_\gamma\Big(s^{u,d}_+\Big)\bigg\}\Bigg\}.
    \end{aligned}
\end{equation}

This form of the value function now allows for its successive application to any initial $V$ to ultimately converge to a fixed point solution. This means that RL schemes such as temporal-difference learning are suitable for finding an appropriate estimate. In this work we adopt the Soft Actor Critic (SAC) \cite{Haarnoja2018-aa} framework with a parameterized critic, protagonist and adversary.

Given a protagonist policy $\pi_{RA}(s\mid\theta)$ and adversary policy $\mu_{RA}(s\mid\beta)$, where $\theta$ and $\beta$ are the parameters of the policy, respectively, we define the RA Q-value function $Q_{RA}(s,u)$ that satisfies $Q_{RA}(s,\pi_{RA}(s))=V_{\gamma}(s,t)$. Note that the RA Q-value function is not conditioned on the adversarial policy, because during deployment, the R3L agent does not have access to the exact disturbance on the system. The adversary however, is applied to the dynamics of the system and acts with an \emph{instantaneous informational advantage} as it is able to factor the protagonist's control input into its decision \cite{Bansal2017-mm}. 

Thus, for a set of collected samples $\mathcal{D}$, the loss function for the parameterized RA Q-value function $Q_{RA}(s,u\mid\psi)$ is given by,

\begin{equation} \label{eq: value_RA_loss}
    L_{Q_{RA}}(\psi)=\mathbb{E}_{s\sim\mathcal{D}}\Big[(Q_{RA}(s,u|\psi)-\hat{Q}_{RA})^2\Big]
\end{equation}

where,

\begin{equation}
    \begin{aligned} \label{eq: q_RA_hat}
        \hat{Q}_{RA}=(1-\gamma)\max\Big\{\ell(s),g(s)\Big\}+\gamma\max\Bigg\{g(s),\min\bigg\{\\\ell(s),\displaystyle\min_{u\in\mathbb{U}}\displaystyle\max_{d\in\mathbb{D}}Q_{RA}\Big(s_+,\pi_{RA}(s_+\mid\theta)\mid\hat{\psi}\Big)\bigg\}\Bigg\}.
    \end{aligned}
\end{equation}

The protagonist has the objective of minimizing the RA Q-value function, hence it is trained via the following loss function $L_{\pi_{RA}}(\theta)$,

\begin{equation} \label{eq: pro_RA_loss}
    \begin{aligned}
        L_{\pi_{RA}}(\theta)=\mathbb{E}_{s\sim\mathcal{D}}\bigg[&Q_{RA}\Big(s,\pi_{RA}(s\mid\theta)\mid\psi\Big) \\&+\alpha_{pro}\log\pi_\theta(u_{RA}\mid s)\bigg]+\eta L_{smooth}.
    \end{aligned}
\end{equation}

where $\alpha_{pro}$ is the temperature coefficient of the entropy and $\eta L_{smooth}$ is a weighted control input smoothing loss calculated as the mean squared error (MSE) between the current and next control input. Comparatively, the adversary has the inverse objective and trains to maximize the RA Q-value function and it's loss function $L_{\mu_{RA}}(\beta)$, is given by,

\begin{equation} \label{eq: adv_RA_loss}
    \begin{aligned}
        L_{\mu_{RA}}(\beta)=-\mathbb{E}_{s\sim\mathcal{D}}\bigg[&Q_{RA}\Big(s,\mu_{RA}(s\mid\beta)\mid\psi\Big)\\&+\alpha_{adv}\log\pi_\theta(u_{RA}\mid s)\bigg]
    \end{aligned}
\end{equation}

where likewise, $\alpha_{adv}$ is the adversary's entropy temperature coefficient. The inclusion of the adversary and it's \emph{instantaneous informational advantage}, does not mean that a real-world disturbance is in fact reacting to the protagonist's action, but rather ensures that the protagonist can at least account for the disturbance, out of all possible disturbances, which would lead to the worst possible outcome. This not only provides robustness in the protagonists control policy, but ensures that the RA Q-value function is not overly optimistic and accounts for indeed the worst case scenario. 

\subsection{Reach-Avoid Feasibility Constrained RL} \label{constrained_sec}

Evidently, the reach-avoid formulation in Section \ref{RA} learns a value function and thereby a policy that is capable of persistent safety whilst reaching the target, but no part of Equation \ref{eq: DRABE} constrains the behavior of the policy. Traditionally this behavior would be captured in the reward function $\mathcal{R}$ of the MDP, so its absence results in a policy that is unrestricted in this aspect. For instance, the policy may cause the system to reach the target region with a forward velocity of $3ms^{-1}$, which for regulation problem would be considered unsafe. One may attempt to explicitly define certain velocity and position limits within either the safety or target margin function however mixing hard task recoverability with soft behavioral preferences can unnecessarily shrink the recoverable set and add inherent complexity. Thus, the alternative of utilizing a constrained MDP with a constraint of the learned RA Q-value function can instead achieve the desired behavior. 

As such we present here the formulation for Recoverability Constrained Reach-Avoid RL (R3L). A key advantage of R3L over conventional CRL is its ability to assess how the current control input affects future safety and recoverability. Traditional CRL formulations typically rely on the expected cumulative cost to evaluate constraint satisfaction, which can obscure individual safety violations, as discussed previously. CRL is also unable to identify whether safe goal-reaching remains possible given a control input, which is precisely what the RA Q-value function encodes. In other words, the RA Q-value function can establish whether a current control input will lead to state from which, no future control policy can accomplish the task safely.

In contrast to \cite{Yu2022-gr}, which focuses on enforcing the persistent safety of the learned policy, R3L leverages a pre-trained RA Q-value function to constrain the learned policy, preserving reach–avoid recoverability. Specifically, rather than requiring only the performance-oriented policy itself to satisfy the reach–avoid objective, the proposed constraint ensures that the selected controls retain the existence of an admissible policy capable of remaining within the recoverable set. This decouples the preservation of reach–avoid recoverability from the optimization of task performance, allowing the learned policy to pursue desirable behaviors without forfeiting the system's ability to safely accomplish the reach–avoid objective. This gives the performance policy greater flexibility because it need not immediately pursue the target. It may prioritize other objectives, provided it does not sacrifice future recoverability.

Before defining the recoverability constrained reach-avoid problem, we first modify the MDP from Section \ref{setup} to account for the cost. Namely this becomes a Constrained MDP (CMDP), $\mathcal{M}_C=\langle\mathcal{S},\mathcal{A},\mathcal{R},\mathcal{P},\mathcal{C},\rho,\gamma\rangle$ where $\mathcal{C}$ is the cost function of the CMDP, which for our problem is the pretrained RA value function $V^*_{RA}(s)$. Our goal is to then find the optimal policy $\pi^*_{perf}$ for the following optimization problem:

\begin{equation}
    \begin{aligned} \label{eq: CRL optim}
        \max_{\pi_{perf}}& \quad\mathbb{E}_{s\sim\rho_0}[V^{\pi_{perf}}_{perf}(s)]\\
        \text{s.t.}& \quad V^*_{RA}(s)\le\beta_{RA}
    \end{aligned}
\end{equation}

Where $V^{\pi_{perf}}_{perf}(s)$ is the reward-based DRL value function such as Equation \ref{eq: DRL_reward}, $V^*_{RA}(s)$ is the optimal pre-trained RA value function, $\beta_{RA}=0$ is the constraint threshold, and $\rho$ is the initial state distribution. 

In CRL, the optimization described by Equation \ref{eq: CRL optim} is difficult to solve due to the off-policy evaluation that is required as a result of the sampling updates \cite{Achiam2017-qo}. Thus Equation \ref{eq: CRL optim} is replaced by a surrogate objective and constraint function that still preserves the constraint but enables an efficient solution to the problem. The most common method of achieving this is via Lagrangian relaxation \cite{Bertsekas1999-zq}, which operates by transforming the constrained problem into a weighted unconstrained problem, where the constraint is considered as a cost and thus can be solved through the primal-dual saddle-point problem:

\begin{equation}
    \max_{\pi_{perf}}\min_{\lambda(\cdot)\ge0}\mathcal{L}(\pi_{perf},
\lambda(s))
\end{equation}

where,

\begin{equation} \label{eq: lagrangian}
    \begin{aligned}
        \mathcal{L}(\pi_{perf},\lambda(s))=&\mathbb{E}_{s\sim d_0}\Big[V^{\pi_{perf}}(s)\Big]\\&-\int_{\mathcal{RA}}\lambda(s) V^*_{RA}(s)ds.
    \end{aligned}
\end{equation}

An important distinction from regular CRL is that here, like in \cite{Yu2022-gr}, we impose the constraint on each state-action pair instead of on the expectation of cumulative costs. This enables the constraint to be applied state-wise, thus eliminating the ability for the expectation to mask mild violations of the constraint and result in an inaccurate $\lambda(s)$ value.

We note that in Equation \ref{eq: lagrangian} the expectation for the performance component value function is taken over the fixed initial distribution of states, whereas because of the state-wise nature of the Lagrangian multiplier, the integral over the subset of recoverable states becomes difficult to solve as this is usually unknown. Methods such as \cite{Yu2022-gr}, which do not utilize a pretrained RA Q-value function, circumvent the issue of this initially unknown subset through sampling from the dataset, but this results in a less accurate evaluation of the constraint in practice.

The advantage of R3L however, is that we do not need to bypass this issue as a direct result of our pretrained RA Q-value function. R3L ensures that when we begin our performance training, we in fact have access to the recoverable subset $\mathcal{RA}$ via the learned near-optimal RA protagonist and RA Q-value function $Q^*_{RA}(s,\pi^*_{RA})$. 

\begin{equation}
    s\in \mathcal{RA}\; \Leftrightarrow \; V^*_{RA}(s)=Q_{RA}^*(s,\pi^*_{RA}(s))\le0
\end{equation}

Therefore we can then more accurately evaluate the surrogate objective and constraint as the expectation over the states within the recoverable subset,

\begin{equation} \label{eq: approx_lagrangian}
    \begin{aligned}
        \hat{\mathcal{L}}(\pi_{perf},\lambda(s))=&\mathbb{E}_{s\sim d_0}\Big[V^{\pi_{perf}}(s)\Big]\\&-\mathbb{E}_{s\sim\mathcal{RA}}\Big[\lambda(s) Q^*_{RA}(s,\pi^*_{RA}(s))\Big].
    \end{aligned}
\end{equation}

This results in a more appropriate loss function, where states that are already irrecoverable do not influence the optimization of both the Lagrangian multiplier and the policy itself. Naturally, the accuracy of the reach-avoid set $\mathcal{RA}$ is governed by how close to optimal the RA Q-value $Q_{RA}$ and policy $\pi_{RA}$ are.

The state-wise weighting term $\lambda(s)$, acts to increase the penalty from the cost in the objective function if the policy violates the constraint, or reduces itself to $0$ if the policy is continuously under the budget of the constraint. This is achieved by utilizing the gradients of the approximated Lagrangian $\hat{\mathcal{L}}\big(\pi_{perf},\lambda(s)\big)$ to obtain a global saddle point $(\pi^*_{perf}, \lambda^*)$. 

As we consider dynamics in continuous-time via Equation \ref{eq: dynamics}, and the Lagrangian multiplier dependent on the current state, we can no longer utilize traditional update methods. Hence, we are required to approximate $\lambda(s)$ as a parameterized neural network $\lambda(s\mid\zeta)$.

Similar to Section \ref{RA} we utilize the SAC framework to learn a performance constrained Q-value $Q_{perf}(s,\pi_{perf}(s)\mid\psi)=V_{perf}(s)$, the recoverable performance policy $\pi_{perf}(s\mid\theta)$, adversary $\mu_{perf}(s\mid\beta)$ and Lagrangian multiplier $\lambda(s\mid\zeta)$.\footnote{Although the parameterization symbols are the same as the policies in Section \ref{RA}, they do not indicate that the parameters of the corresponding policies are the same.}

Each of the networks' parameters can then be updated via optimization of the following loss functions given a set of collected samples $\mathcal{D}$, where $u=\pi_{perf}(s)$ and $u_{RA}=\pi_{RA}(s)$ are the control inputs chosen by the performance and RA policies respectively:

\begin{equation} \label{eq: value_loss}
    L_{Q_{perf}}(\psi)=\mathbb{E}_{s\sim\mathcal{D}}\Big[(Q_{perf}(s,u_{perf}|\psi)-\hat{y}_{perf})^2\Big]
\end{equation}

where,

\begin{equation}
    \begin{aligned} \label{eq: q_hat}
        \hat{y}_{perf}=r(s,u_{perf})+\gamma\mathbb{E}_{s'\sim\mathcal{D}}\Big[Q&(s',u_{perf}'\mid\psi)\\&-\alpha \log\pi_\theta(u_{perf}'\mid s')\Big]
    \end{aligned}
\end{equation}

The protagonist has the objective of maximizing the performance Q-value function, hence it is trained via the following loss function $L_{\pi_{perf}}(\theta)$,

\begin{equation} \label{eq: pro_loss}
    \begin{aligned}
        L_{\pi_{perf}}(\theta)=\mathbb{E}&_{s\sim\mathcal{D}}\Big[-Q_{perf}\Big(s,u_{perf}\mid\psi\Big)\\&+\alpha_{pro}\log\pi_\theta(u_{perf}\mid s)\Big]\\&+\mathbb{E}_{s\sim\mathcal{RA}}\Big[\lambda_\zeta(s)Q_{RA}(s,u_{RA})\Big] \\&+\eta L_{smooth}.
    \end{aligned}
\end{equation}

where $\alpha_{pro}\log\pi_\theta(u_{perf}\mid s)$ is the entropy term for the protagonist in the SAC algorithm, and $\eta L_{smooth}$ is the same control input smoothing loss used by the RA policy. The adversary has the inverse objective and trains to minimize the performance Q-value function. As such, it's loss function $L_{\mu_{RA}}(\beta)$, is given by,

\begin{equation} \label{eq: adv_loss}
    \begin{aligned}
        L_{\mu_{perf}}(\beta)=\mathbb{E}_{s\sim\mathcal{D}}\bigg[&Q_{perf}\Big(s,\mu_{perf}(s\mid\beta)\mid\psi\Big)\\&+\alpha_{adv}\log\pi_\theta(u_{perf}\mid s)\bigg]
    \end{aligned}
\end{equation}

where $\alpha_{adv}\log\pi_\theta(u_{perf}\mid s)$ is the adversary's entropy term.

The state-dependent Lagrangian multiplier network is also updated to minimize the Lagrangian with respect to $\lambda(s)$ via:

\begin{equation} \label{eq: lambda_loss}
    \mathcal{L}_\lambda(\zeta)=-\mathbb{E}_{s\sim\mathcal{RA}}\Big[\lambda(s\mid\zeta)Q_{RA}(s,u_{perf})\Big]
\end{equation}

\subsection{Learning Framework}

Consequently, the constrained problem in our method requires a pre-trained RA Q-value function and RA policy, hence, we perform a two-stage learning process. First the RA Q-value and RA policy are trained until sufficient accuracy in the RA Q-value function is achieved. It is important that the RA agents are trained sufficiently because their accuracy can have a direct influence on the optimality of the R3L performance policy. The nature of Equation \ref{eq: DRABE} means that initially all states will be considered as irrecoverable except those very close to the target. As training progresses and the policy begins to behave less stochastically, the more the RA Q-value function updates toward the correct sign and value. Therefore, a sufficient number of gradient steps are required to achieve appropriate accuracy. 

With a pretrained RA Q-value and RA policy, we are now well posed to complete stage two of the training process as outlined in Section \ref{constrained_sec}. The training process is carried out almost identically to stage one, but with the corresponding objectives and training targets. It is important to note that the weights for the pre-trained RA Q-value and RA policy should be frozen so that they do not update with the incorrect targets. 

For simplicity, the models in both stages have the same network size and hyperparameters but it is possible to modify these parameters between the two training stages to improve performance and efficiency. Further network and training information can be found in Appendix \ref{app: training_and nets} while the details of the two stage training algorithm can be found in Algorithm \ref{alg: R3L}

\begin{algorithm}[t]
    \caption{Two-Stage R3L Training Framework}
    \label{alg: R3L}
    \begin{algorithmic}[1]
        \Require System MDP $\mathcal{M}$,
        reach-avoid margins $\ell(s),g(s)$,
        constraint threshold $\beta$
        \Ensure Trained R3L policy $\pi_{\theta}$, Trained RA Q-Value function $Q^{RA}_\psi$, Trained R3L Q-Value function $Q^{perf}_\psi$
        
        \Statex \textbf{Stage I: Reach-Avoid Pretraining}
        \State Initialize RA critic $Q_{\psi}^{RA}$,
        protagonist $\pi_{\theta}^{RA}$,
        and adversary $\mu_{\beta}^{RA}$ and replay buffer $\mathcal{D}_{RA}$
        
        \For{$k=1,\ldots,N_{RA}$}
            \State Collect transitions using
            $\pi_{\theta}^{RA}$ and
            $\mu_{\beta}^{RA}$
            \State Store transitions in
            $\mathcal{D}_{RA}$
            \State Sample minibatch
            $\mathcal{B}_{RA}
            \sim\mathcal{D}_{RA}$
            \State Update $Q_{\psi}^{RA}$
            using loss from Equation \ref{eq: value_RA_loss}
            \State Update $\pi_{\theta}^{RA}$
            and $\mu_{\beta}^{RA}$
            using Equations \ref{eq: pro_RA_loss} and \ref{eq: adv_RA_loss}
            \State Update RA target networks
        \EndFor
        
        \State Freeze pretrained RA critic
        $Q_{\psi}^{RA}$
        
        \Statex \textbf{Stage II: Constrained R3L Training}
        \State Initialize R3L critic $Q_{\psi}^{perf}$,
        protagonist $\pi^{perf}_{\theta}$,
        and adversary $\mu^{perf}_{\beta}$
        \State Initialize multiplier network
        $\lambda_{\zeta}(s)\geq 0$
        \State Initialize replay buffer $\mathcal{D}$
        
        \For{$k=1,\ldots,N_{R3L}$}
            \State Collect transitions using
            $\pi^{perf}_{\theta}$ and $\mu^{perf}_{\beta}$
            \State Store transitions in $\mathcal{D}$
            \State Sample minibatch
            $\mathcal{B}\sim\mathcal{D}$
            \State Update $Q^{perf}_{\psi}$
            using loss from Equation \ref{eq: value_loss}
            \State Evaluate frozen RA critic
            $Q_{\psi}^{RA}(s,u_{perf})$
            \State Update R3L policy $\pi^{perf}_{\theta}$
            using loss from Equation \ref{eq: pro_loss}
            \State Update adversary $\mu^{perf}_{\beta}$
            using loss from Equation \ref{eq: adv_loss}
            \State Update multiplier parameters
            $\zeta$ using loss from Equation \ref{eq: lambda_loss}
            \State Update R3L target networks
        \EndFor
        
        \State \Return $\pi_{\theta}$, $Q^{RA}_\psi$, $Q^{perf}_{\psi}$
    \end{algorithmic}
\end{algorithm}

\section{Experiments}
To demonstrate the capability of R3L we test the learned control policy on a continuous-time, nonlinear dynamical system. The system is a double integrator 3 Degree of Freedom (DOF) obstacle avoidance environment which is insightful because it is a simplified, yet complex enough problem to analyze the effectiveness of the proposed solution. The obstacle and target definitions are common within real-life engineering problems and provide a strong baseline demonstration for future work to build upon. The following subsections highlight the near-optimal performance of the R3L policy, its ability to correctly characterize the trajectory-wise safety of the system, be robust to disturbances, both controlled and from random noise and how scaling the margin functions allows for a more accurate zero-level set boundary of the reach-avoid value function. We demonstrate its superior constraint satisfaction as compared to regular SAC whilst maintaining comparable performance. https://ieeecss.org/publication/transactions-automatic-control

\subsection{Simulation Setup - 3 DOF Obstacle Avoidance}

In the simulation environment, the 3 degrees of freedom are $x$ and $y$ translational motion and an angular rotation $\theta$, represented by the state vector $\mathbf{x}=[x,y,\theta,v_x,v_y,\omega]^\top$, whilst the control input vector is given by $\mathbf{u}=[a_x^b, a_y^b, \alpha]^\top$, where the '$b$' superscript denotes accelerations are in the body frame. Considering the control inputs relative to the body frame of the vehicle, results in coupling between the rotation of the vehicle and the translational acceleration, adding to the complexity in the dynamics. The learned adversary policy is capable of executing disturbances $\mathbf{d}\in[-0.2\mathbf{u},0.2\mathbf{u}]$, whilst the goal of the control policy is to regulate all of the states $\mathbf{x}$, except for $\theta$, as the target is reached and all obstacles are avoided. The goal for the $\theta$ state is to align the front of the vehicle (x-axis in the body frame) in the direction of the inertial velocity vector. 

In order to supplement the learning of the R3L agent, we design the observation vector $\mathbf{o}\in\mathbb{R}^{6+3\cdot k}$ of the system as

\begin{equation*}
    \mathbf{o}=\begin{bmatrix}
        x-x_{obs} \\ y-y_{obs} \\ \theta \\ v_x \\ v_y \\ \omega \\ \{x_{obs,dir}^k, y_{obs,dir}^k, g_x^k\}^{N_{obs}}_{k=1}
    \end{bmatrix},
\end{equation*}

where $x\in [0,4],y\in[0,2]$ are inertial frame positions, $\theta\in[-\pi,\pi]$ is the angular rotation of the vehicle, $v_x,v_y$ are the translational velocities, $\omega$ is the angular rate and $\{x_{obs,dir}^k, y_{obs,dir}^k, g_x^k\}^{N_{obs}}_{k=1}$ is the relative x-direction, y-direction and safety margin set for each obstacle, respectively. Including the specific obstacle information keeps the RA value function learning process agnostic to the target and obstacles, thus enabling a generalized learning process. 

Both the safety and target margin functions are defined as the maximum signed distance functions from the current position to the obstacles and targets respectively.

\begin{equation}
    g(\mathbf{x})=\max_{i=1,..,N_{obs}}-\sqrt{(x-x_{obs,i})^2+(y-y_{obs,i})^2} 
\end{equation}

\begin{equation}
    \ell(\mathbf{x})=\sqrt{(x-x_{target})^2+(y-y_{target})^2} 
\end{equation}

In our particular experiment, the environment consists of multiple obstacles $N_{obs}$, and only one target, hence $\ell(\mathbf{x})$ does not require a $\max$. Our user-defined notation of safety in Equations \ref{eq: g_x} and \ref{eq: l_x}, where negative values indicate desirable values, results in the use of $\max$ instead of $\min$ to extract the nearest instance of violation of the margin functions. 

Further details of the state and action space, the reward function and the dynamics of the system are provided in Appendix \ref{app: env_details}.

\subsection{Policy Performance}

To analyze the performance of R3L, we run evaluation simulations with initial conditions (IC)'s that span the entire discretized x-y plane, with initial velocities and angles set to zero. For the reach-avoid pre-learning phase, we determine the success rate of the policy as the percentage of IC's that safely reach the target, whilst for the final R3L agent, success is determined by regulation of the states within a given tolerance. 

\begin{figure}[hbt!]
    \centering
    \includegraphics[width=\linewidth]{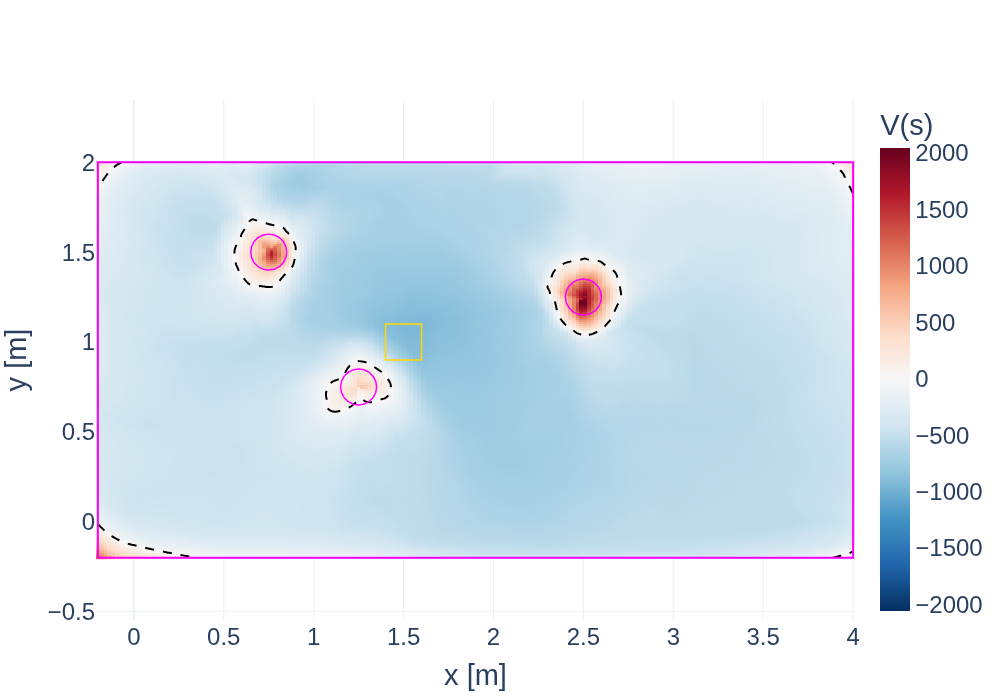}
    \caption{Value function slice of the RA Q Value and RA policy representing the recoverable regions. Red shading indicates irrecoverable states whilst blue shading indicates the recoverable states.}
    \label{fig:aara_value}
\end{figure}

To evaluate the accuracy of the RA Q-Value function, we analyze a slice of the learned 9-D RA Q Value function. Each slice is the evaluation of the RA Q-value function at each discretized point on the x-y positional grid, with all other states fixed, with each axis being discretized into a grid resolution of $200\times200$. Figure \ref{fig:aara_value} evaluates the value function for initial velocities and angular states of zero. We see that the value function has high accuracy in the estimation of the recoverable subset of states, as when the initial velocities are all zero, it is possible to remain recoverable from all states outside of the obstacles. The obstacles are the magenta circles and the target is the yellow rectangle. Note that the boundary of the environment is also an 'obstacle'. The color bar indicates the Q-value of the state action pair, and the dotted line indicates the subzero level set of the value function, which is the boundary of the RA set. Whilst there exists some leakage around each obstacle, the leakage pessimistically overestimates the RA value. This pessimism is a direct consequence of the worst-case scenario evaluation of Equation \ref{eq: DRABE}, in which the value is made up of the \emph{least recoverable} margin function, ensuring that the value always captures if a failure is possible. This value function is calculated at the end of the first stage of training and utilizes the RA policy for evaluation. The success rate of the policy simulated from every IC on the x-y grid was 97.83\%. 

\begin{figure}[hbt!]
    \centering
    \includegraphics[width=\linewidth]{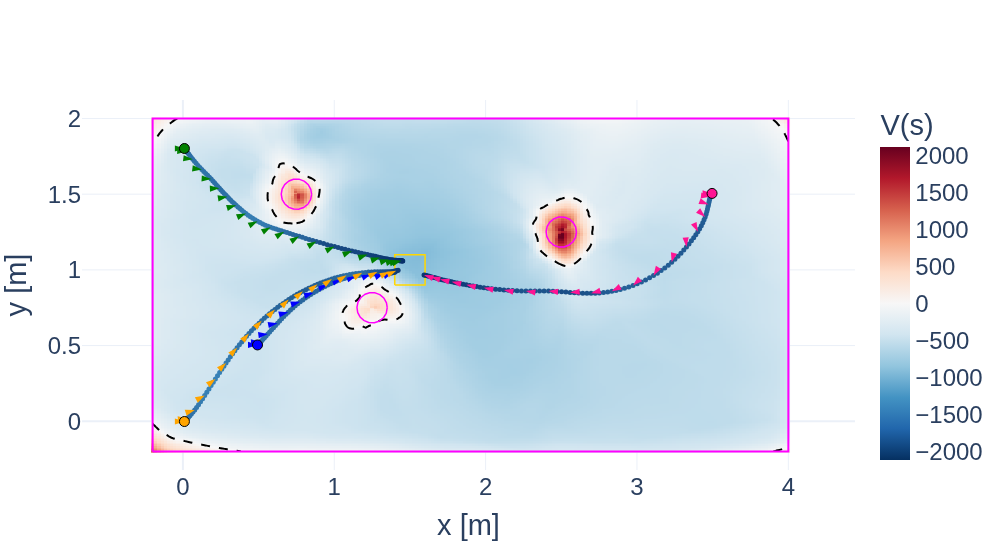}
    \caption{Four nominal trajectories controlled via R3L, successfully achieving the task without violating the constraint.}
    \label{fig:aara_c_traj}
\end{figure}

Similarly, Figure \ref{fig:aara_c_traj} depicts four nominal trajectories of the learned R3L agent demonstrating that it can easily avoid the obstacles, and achieve the target reaching goal with acceptable state regulation. During the entirety of each trajectory, no constraint violations occurred, indicated by the blue coloring of the trajectory itself. For the evaluation IC's, R3L was able to achieve a success rate of 98.86\%. 

\begin{figure}[hbt!]
    \centering
    \includegraphics[width=\linewidth]{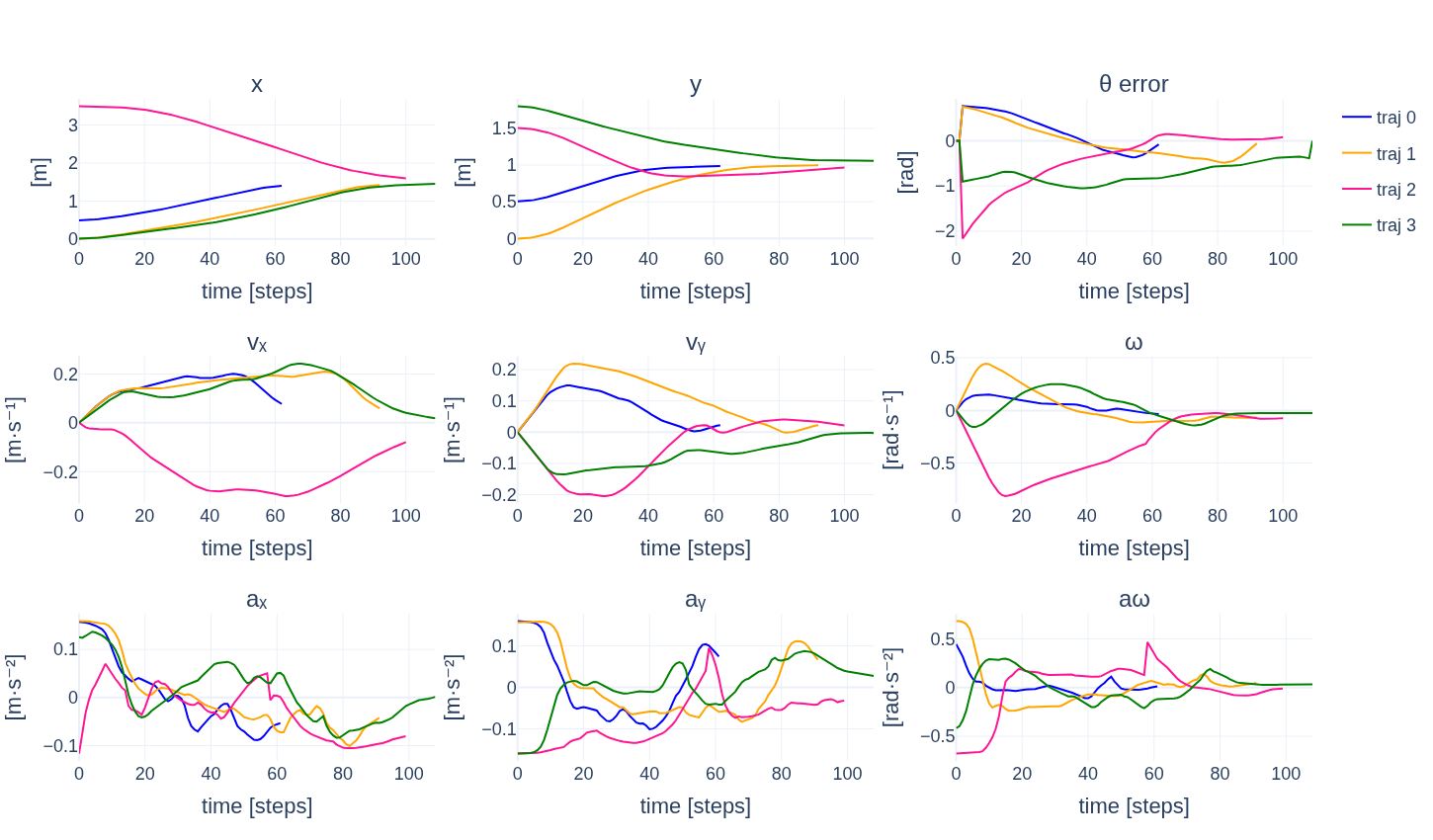}
    \caption{State and control history plots for the four nominal trajectories, showing state regulation and realistic control trajectories.}
    \label{fig:aara_c_states}
\end{figure}

It is evident by the state and control histories in Figure \ref{fig:aara_c_states} that the control policy learned by R3L is both near-optimal and feasible. The control smoothing loss in Equation \ref{eq: pro_loss} improves the often 'bang bang'-like control demands that optimal control solutions or other RL methods generate. Likewise the trajectories, whilst remaining recoverable take an efficient path to the target. Interestingly, each of the trajectories demonstrate almost immediate awareness of the obstacle blocking its path, and take the appropriate action to remain recoverable. Comparatively, the trajectory and state and control plots from the RA policy from stage one are included in Appendix \ref{app: extra_plots} and do not show this level of performance. We also include additional experiments from a wide range of random IC's in the same Appendix \ref{app: extra_plots}.

\subsection{Trajectory Wise Safety Accuracy}

\begin{figure}[hbt!]
    \centering
    \begin{subfigure}[t!]{0.46\linewidth} 
        \centering
        \includegraphics[width=\linewidth]{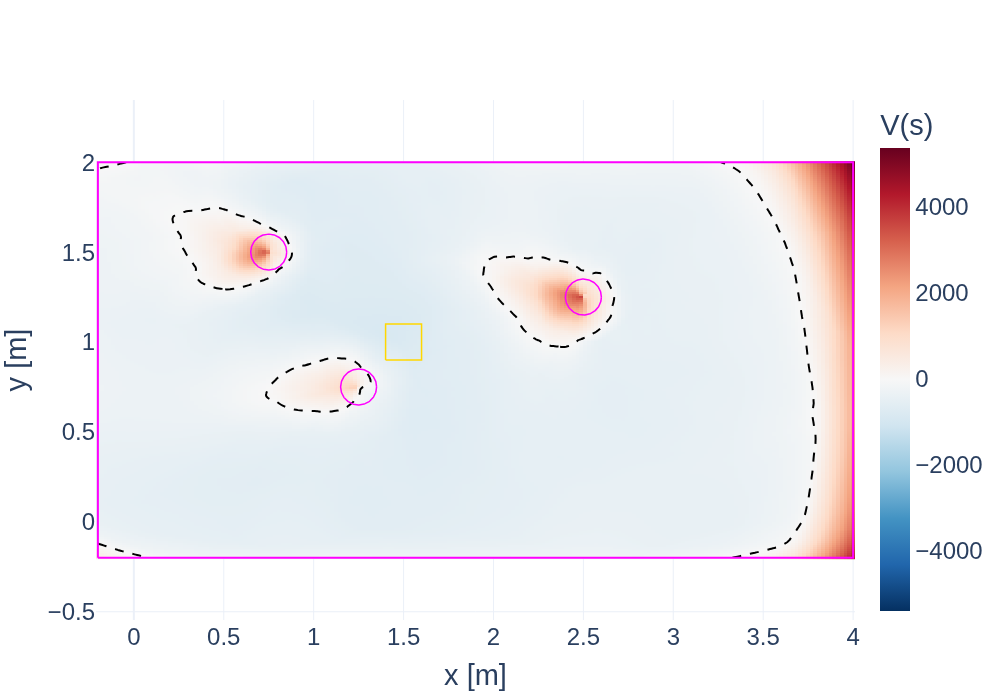}  
        \caption{R3L Value function with positive $v_x$.}
        \label{fig:aara_v_px}
    \end{subfigure}
    \hspace{0.5em}
    \begin{subfigure}[t!]{0.44\linewidth}
        \centering
        \includegraphics[width=\linewidth]{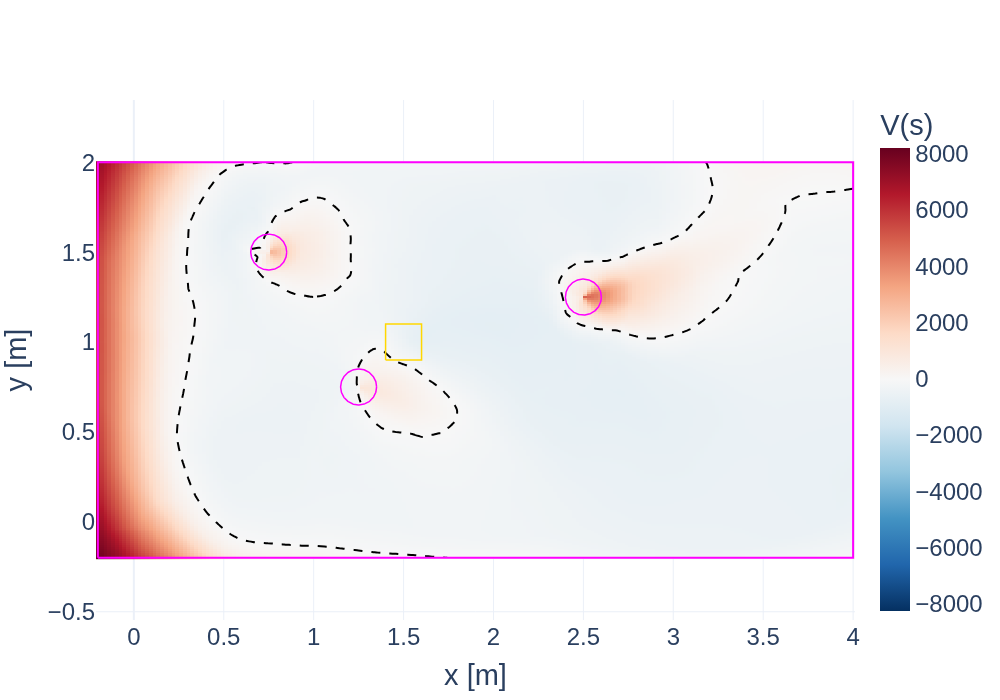}  
        \caption{R3L Value function with negative $v_x$.}
        \label{fig:aara_v_nx}
    \end{subfigure}
    \begin{subfigure}[t!]{0.45\linewidth}
        \centering
        \includegraphics[width=\linewidth]{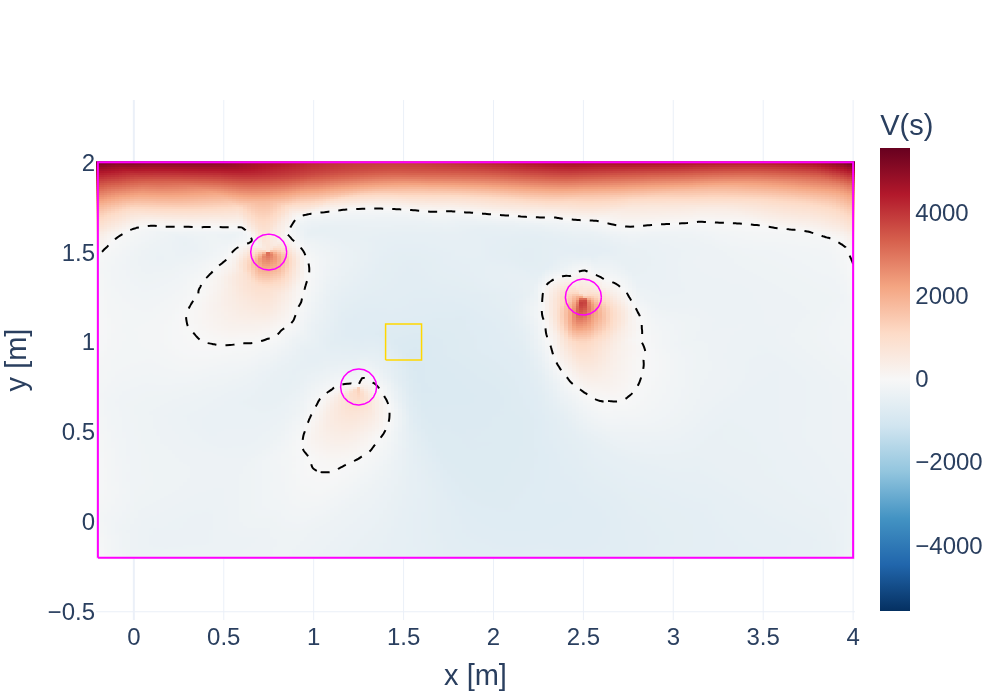}   
        \caption{R3L Value function with positive $v_y$.}
        \label{fig:aara_v_py}
    \end{subfigure}
    \hspace{0.5em}
    \begin{subfigure}[t!]{0.44\linewidth}
        \centering
        \includegraphics[width=\linewidth]{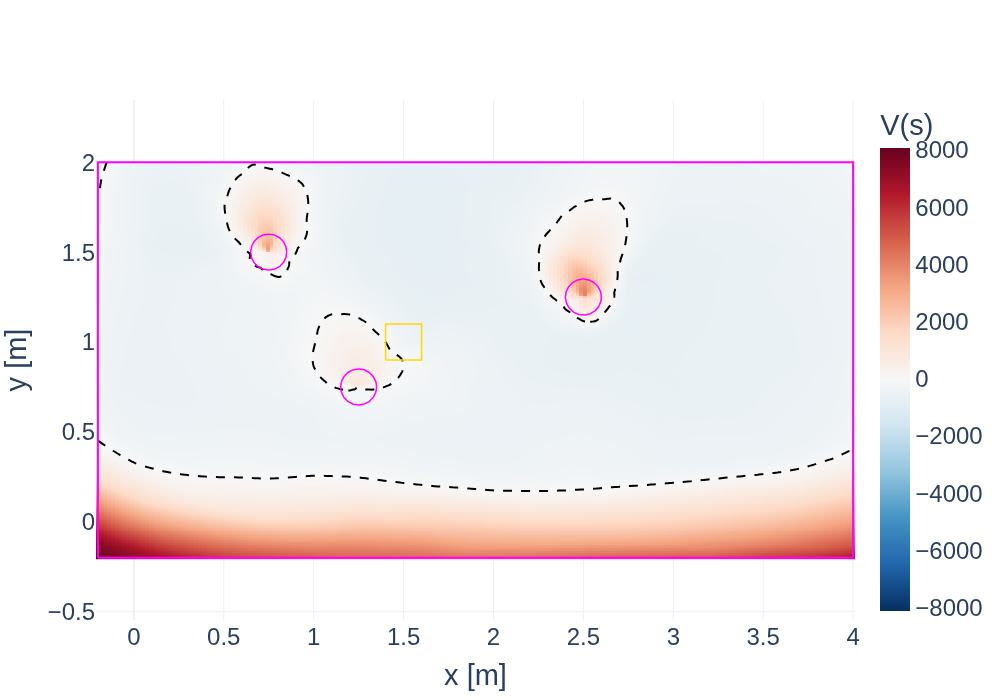}  
        \caption{R3L Value function with negative $v_y$.}
        \label{fig:aara_v_ny}
    \end{subfigure}
    \begin{subfigure}[t!]{0.44\linewidth}
        \centering
        \includegraphics[width=\linewidth]{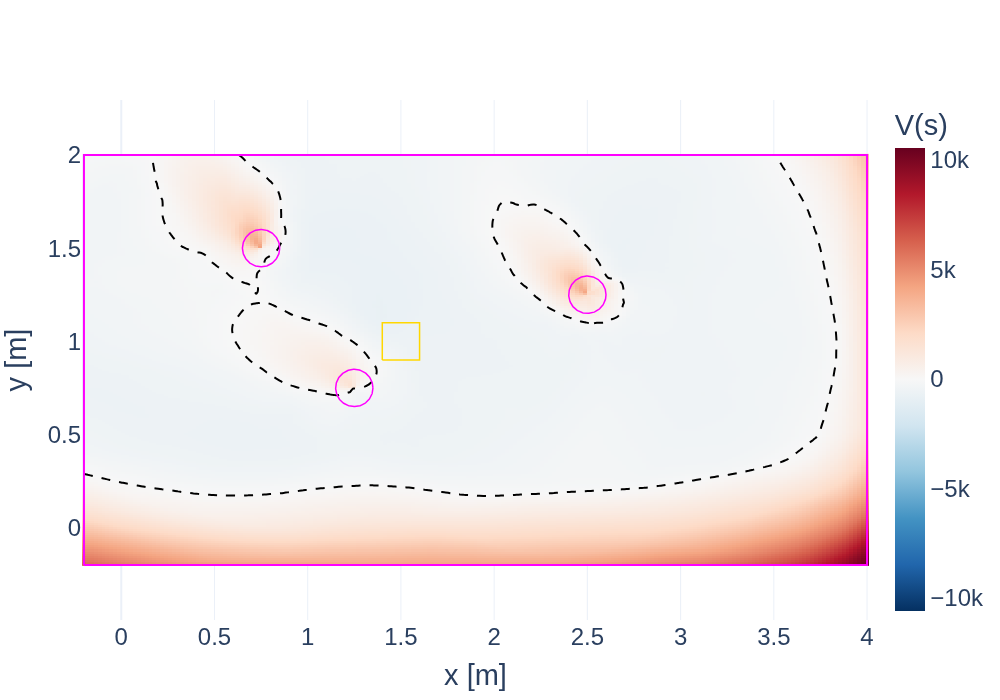}  
        \caption{R3L Value function with positive $v_x$ and negative $v_y$.}
        \label{fig:aara_v_pxny}
    \end{subfigure}
    \caption{RA Q-Value function for IC's with varying initial velocities demonstrating understanding of inevitable failure.}
    \label{fig:aara_values}
\end{figure}

One of prominent advantages of reach-avoid safety over other safety methods is in the difference between instantaneous failure and inevitable failure, which can easily be conceptualized with the notion of inertia. Given a limited control input, and a high inertia, the system may be instantaneously safe, but cannot exert any control policy to prevent failure in the future. The RA value function is designed to capture this phenomenon, as evident in Figure \ref{fig:aara_value}. Figure \ref{fig:aara_v_px} evaluates the RA Q-value function with a positive x velocity, and shows that the subzero level set of the value function is shifted to the left, to indicate the states where this inertia is insurmountable. Likewise, Figure \ref{fig:aara_v_py} displays this same effect for a positive y velocity, and Figures \ref{fig:aara_v_nx} and \ref{fig:aara_v_ny} for the negative velocities. Finally, Figure \ref{fig:aara_v_pxny} shows how the combination of initial velocities is also accounted for by the learned RA Q-value function. This demonstrates the capability of the network to learn accurate values that align with the trajectory-wise notion of safety.

\begin{figure}
    \centering
    \includegraphics[width=\linewidth]{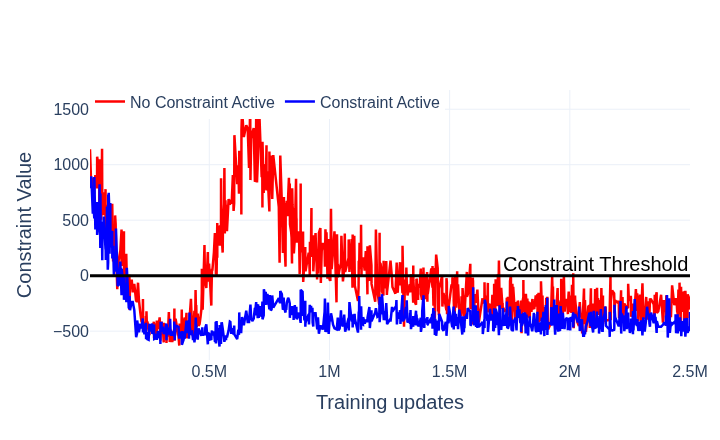}
    \caption{Comparison of the constraint satisfaction between R3L and an unconstrained counterpart.}
    \label{fig:constriant_comp}
\end{figure}

Comparing our R3L agent to one that is trained identically but without the RA Q-value function constraint, proves the efficacy of the constraint and how the policy learns to always become recoverable quickly. Figure \ref{fig:constriant_comp} compares R3L to a likewise trained, unconstrained agent and shows how after the initial exploratory learning steps, R3L never violates the constraint, thereby always remaining recoverable. However, without the constraint, the unconstrained agent immediately begins to re-violate the threshold and enter the irrecoverable set of states. Interestingly, the unconstrained agent, despite its violations, achieves comparable success and optimality to R3L. The comparable plots for Figures \ref{fig:aara_c_traj} and \ref{fig:aara_c_states} for the SAC policy trained without constraints are in Appendix \ref{app: no_constraint}. While this work does not guarantee zero-training time violations, coupling R3L with those methods, may allow for guaranteed online learning of a policy in different or changing environments. That is to say, once R3L gains an understanding of the environment and system dynamics, it remains comfortably within the recoverable region whilst optimizing its task-based performance. 

\FloatBarrier

\subsection{Disturbance Robustness}

The improved robustness as a result of the adversary is evident in the success rate of rollouts of the control policy from all of the evaluation IC's. Naturally, rollouts that begin within the obstacles automatically fail, hence for the given environment, the analytical maximal success rate is $99\%$. Even with the adversarial policy capable of exerting $20\%$ of the maximum control against R3L, the R3L agent was able to achieve the aforementioned success rate of $98.86\%$. 

\begin{figure}
    \centering
    \includegraphics[width=\linewidth]{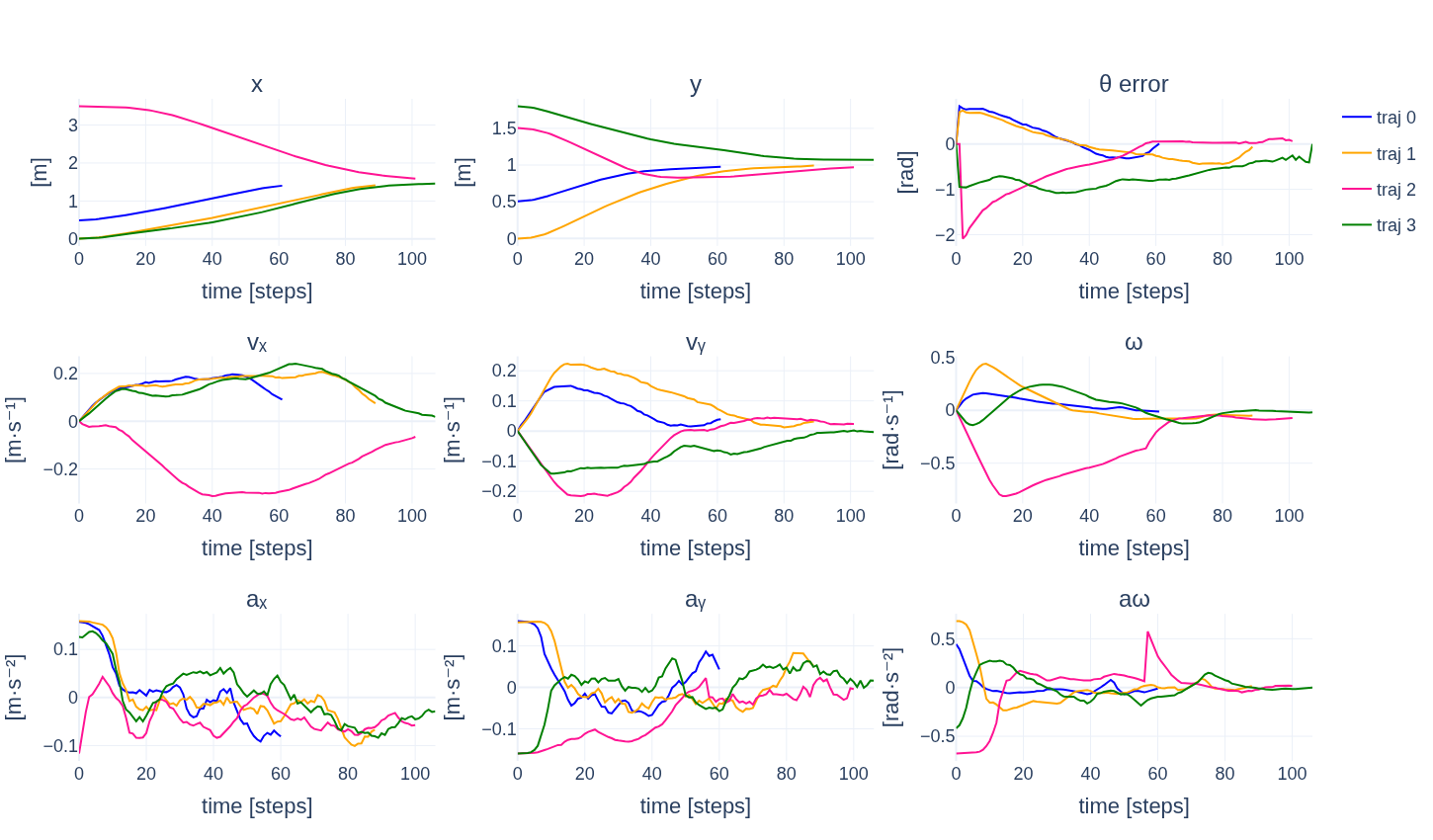}
    \caption{State and control histories with random noise disturbances.}
    \label{fig:aara_random_noise}
\end{figure}

The trajectories from Figures \ref{fig:aara_c_traj} and \ref{fig:aara_c_states} both include the disturbance imposed by the learned adversary in the calculation of each dynamical step, whereas Figure \ref{fig:aara_random_noise} depicts the state and control histories of rollouts with random noise injected at the same 20\% maximal limit as the adversary. We notice little to no difference in the trajectories or success rate. This random noise can be representative of sensor or actuator noise, errors in dynamical modeling or unaccounted disturbances like wind in the system, and being able to account for these errors is highly desirable in a control system such as R3L where fast deployments and online learning are becoming evermore prominent. 

\begin{figure}
    \centering
    \includegraphics[width=\linewidth]{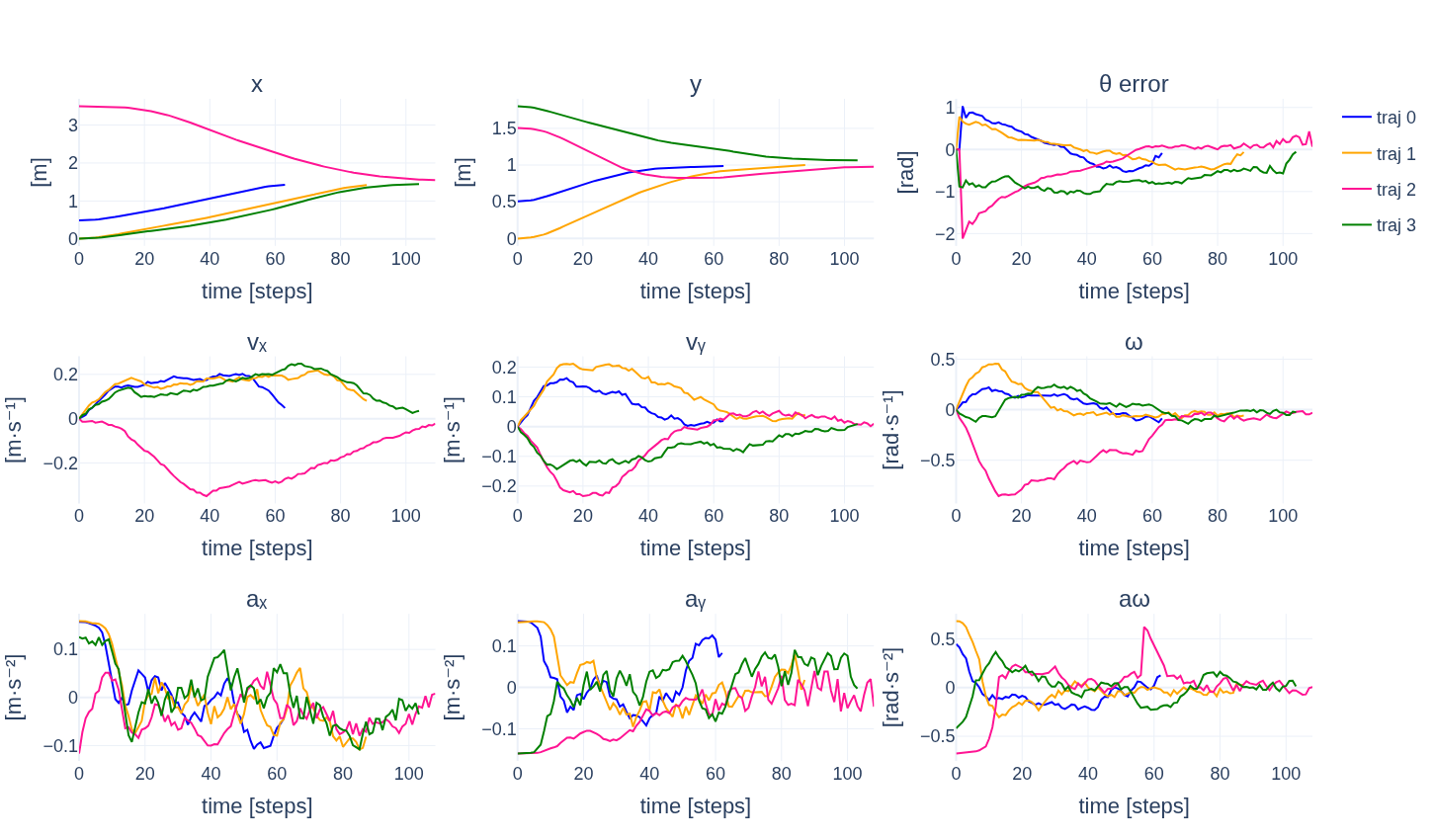}
    \caption{State and control histories with random noise disturbances up to 50\% of the control limits.}
    \label{fig:aara_large_noise}
\end{figure}

In order to demonstrate the complete robustness of R3L, Figure \ref{fig:aara_large_noise} depicts the state and control histories when the maximal disturbance is increased to 50\% of the total control authority. Whilst this may be highly unrealistic in nominal conditions, rare or one-off occurrences may result in a spike in the modeling error for the system, and given the results in Figure \ref{fig:aara_large_noise}, R3L is still able to successfully remain recoverable and complete the goal, albeit with less optimality. Both the state and control histories become far less smooth, but only as a result of the significant effect the disturbance is now allowed to have. 

\FloatBarrier

\subsection{Zero-Level Set Boundary Accuracy}

An interesting result arises from introducing a scaling factor to the safety and target margin functions. Multiplying the raw margin functions, $g(s)$ and $\ell(s)$, by some positive coefficient can drastically improve the accuracy of the learned Q-value function boundary. The boundary is particularly important because of the fact that it describes the exact point at which you become irrecoverable, so accurately learning the location of the boundary is vitally important. Furthermore, an accurate boundary can improve how optimal the constrained performance policy is allowed to be. If the boundary is overly conservative and falsely labels states as irrecoverable, then the performance policy would be severely limited and may lead to a sub-optimal policy.

\begin{figure}
    \centering
    \includegraphics[width=\linewidth]{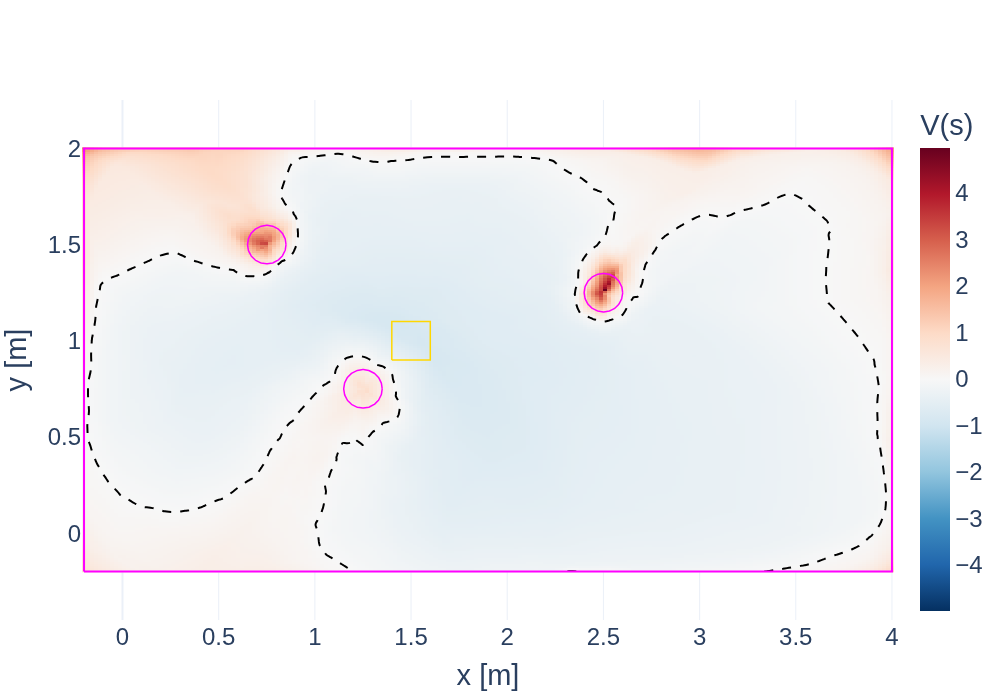}
    \caption{RA Q-value function trained on margin functions with a scaling factor of $4$.}
    \label{fig:aara_v_low_scale}
\end{figure}

The R3L agent used in Figure \ref{fig:aara_value} was learned with a scaling factor of $4096$ and shows high accuracy and well-posed behavior to changes in states, as shown in Figure \ref{fig:aara_values}. Comparatively, Figure \ref{fig:aara_v_low_scale} was trained with a scaling factor of $4$, and shows far more inaccuracy in the form of value leakage around the obstacles. The scaling value of $4096$ was chosen through trial and error to be arbitrarily large whilst providing reasonable results.

While there is no theoretical basis for a scaling factor to improve the accuracy of the learned boundary of the value function, we can attribute this improvement to the fact that a lower scaling factor can lead to a less diverse and flat gradient function. The gradient function controls the updating and learning of the network, so having steeper gradients may result in faster and better learning. But without a distinct method to measure the accuracy of the learned boundary in comparison to the exact boundary, we cannot quantify the relationship between the error and scaling factor, and thus leave this for future investigation. 

\section{Conclusion}

In this work we developed R3L, a recoverability constrained reach-avoid reinforcement learning agent, capable of near-optimal but recoverability assured control. We demonstrate the need for the reach-avoid framework to be paired with a constrained MDP to improve it's performance and show that we are able to achieve a high levels of success and performance. R3L is an inherently robust agent thanks to its learned adversary, and is able to formulate a more accurate constraint satisfaction procedure. Many of the capabilities and advantages of this framework are outlined in this work, but ultimately open up further questions for the capability of R3L in real-world deployment applications. nevertheless, we see R3L as another step toward the direction of guaranteed safe reinforcement learning agents through the lens of Hamilton Jacobi Reachability. 

\section{Future Work}

The success of our constrained reach-avoid agent leads to a number of avenues of future work that are interesting to explore. First the robustness as a consequence of the learned adversary, to unknown modeling errors would be effectively demonstrated through the real world testing of the learned policy. Specifically, a testbed with high level accuracy in modeling the dynamics of the system, but that still provides non-negligible disturbances would test the robustness of the system \cite{Zappulla2017-jb, Huang2022-vn}. The Sim-to-Real gap is a problem in numerous RL domains, and expanding this work to real-life simulation testbeds, along with more complex dynamical problems would progress this area. 

We also note an area of future work to be in the development of theoretical guarantee bounds for the learned policy. Works such as \cite{Hofgard2024-qi} have developed bounds for other deep HJ reachability agents, but require restrictive structures or assumptions in order to provide hard guarantees or verification. Removing or reducing these restrictions would enable more general verification.  

Finally, it is clear that many of the HJ and RA works focus on state-space representations of the dynamics and system, but the integration of DRL into this problem type has opened avenues for End-to-End (E2E) control systems as in \cite{Nakamura2025-lp, Nehma2026-zm}. Introducing image-based observations and latent states poses questions related to how margin functions are established or learned.

\bibliographystyle{plain}
\bibliography{root}

\appendices
\section{Training and Network Setup} \label{app: training_and nets}

Here we provide details on the networks and training for R3L. For simplicity between both stages of training, that is for the RA Q-value and policy, and the final R3L Q-value and policy networks, we maintain the same number of hidden layers and neurons per layer. The critics (Q-Value functions) contain 2 hidden layers with 512 neurons per layer, and the actors (control policies) and adversaries also have 2 hidden layers but with 256 neurons per layer. This makes each agent very fast and easy to train. All activations are the ReLU activation function. Each network has its learning rate and the overall time discounting $\gamma$ annealed during the training process. $\gamma$ begins at $0.95$ and anneals over the early stages of training to $0.999999$. 

We utilize a batch size of 128 and keep a replay buffer size of 200,000 transitions resulting in very low VRAM usage ($<3GB)$, which makes it more compatible with edge computing in the future. As well as that, too large of a replay buffer and stale transitions can affect the learning of the value function, but too little move the fixed point and result in low success rates.

\section{3 DOF Obstacle Avoidance Implementation Details} \label{app: env_details}
The states of the 3 DOF simulation are given the following bounds: $x\in[-0.2,4]$, $y\in[-0.2,2]$, $v_x\in[-0.5,0.5]$, $v_y\in[-0.5,0.5]$, $\theta\in[-\pi,\pi]$ and $\omega\in[-\pi/4,\pi/4]$. Whilst the control authority is bounded by $a_x\in[-0.16,0.16]$, $a_y\in[-0.16,0.16]$ and $a_\omega\in[-0.7,0.7]$. These particular set of bounds are chosen to mimic the ABV testbed hardware that is set up at The Autonomy Lab at Florida Institute of Technology. As we plan to test R3L on real-time hardware, we decided to mimic the system dynamics as close as possible. 

No friction or gravity is considered in this problem, akin to a spacecraft translating in orbit, thus the dynamics of the problem are as follows:

\begin{equation}
    \begin{aligned}
        \dot{x}&=v_x\\
        \dot{y}&=v_y\\
        \dot{\theta}&=\omega\\
        \dot{v}_x&=\cos\theta\cdot a_x^b-\sin\theta\cdot a_y^b\\
        \dot{v}_y&=\sin\theta\cdot a_x^b+\cos\theta\cdot a_y^b\\
        \dot{\omega}&=\alpha
    \end{aligned}
\end{equation}    

The integration of the system dynamics is completed via simple Euler integration, $\mathbf{x}_{k+1}=\mathbf{x}_k+\dot{\mathbf{x}}_k\Delta t$, with a timestep of $\Delta t=0.1$ sec and the environment has a timeout after 30 seconds.

For the performance stage of learning, the reward function for the R3L agent is given as:

\begin{equation} \label{eq: reward_function}
    \begin{aligned}
        r(\mathbf{s,u})= &-\lVert\mathbf{x}_{obs}-\mathbf{x}\rVert -3\lvert v_x\rvert-3\lvert v_y\rvert\\&-2\Bigg\lvert\arctan\Big(\frac{v_y}{v_x}\Big)-\theta\Bigg\rvert-\lvert\omega\rvert\\&-\sqrt{25a_x^2+25a_y^2+4a_\omega^2}
    \end{aligned}
\end{equation}

where $x_{obs}$ indicates the position of the target and $x$ is the position of the agent. To gain an accurate heading target, the $\arctan$ of the velocity is considered, whilst a scaled 2-norm of the control penalty is used to account for the greater control authority of $a_\omega$. 

\section{RA Policy Trajectories} \label{app: extra_plots}

In order to compare the difference in behavior between the RA policy and R3L, we present the state and control trajectories for the same four nominal trajectories as shown in Figure \ref{fig:aara_c_traj}. 

\begin{figure}[hbt!]
    \centering
    \includegraphics[width=\linewidth]{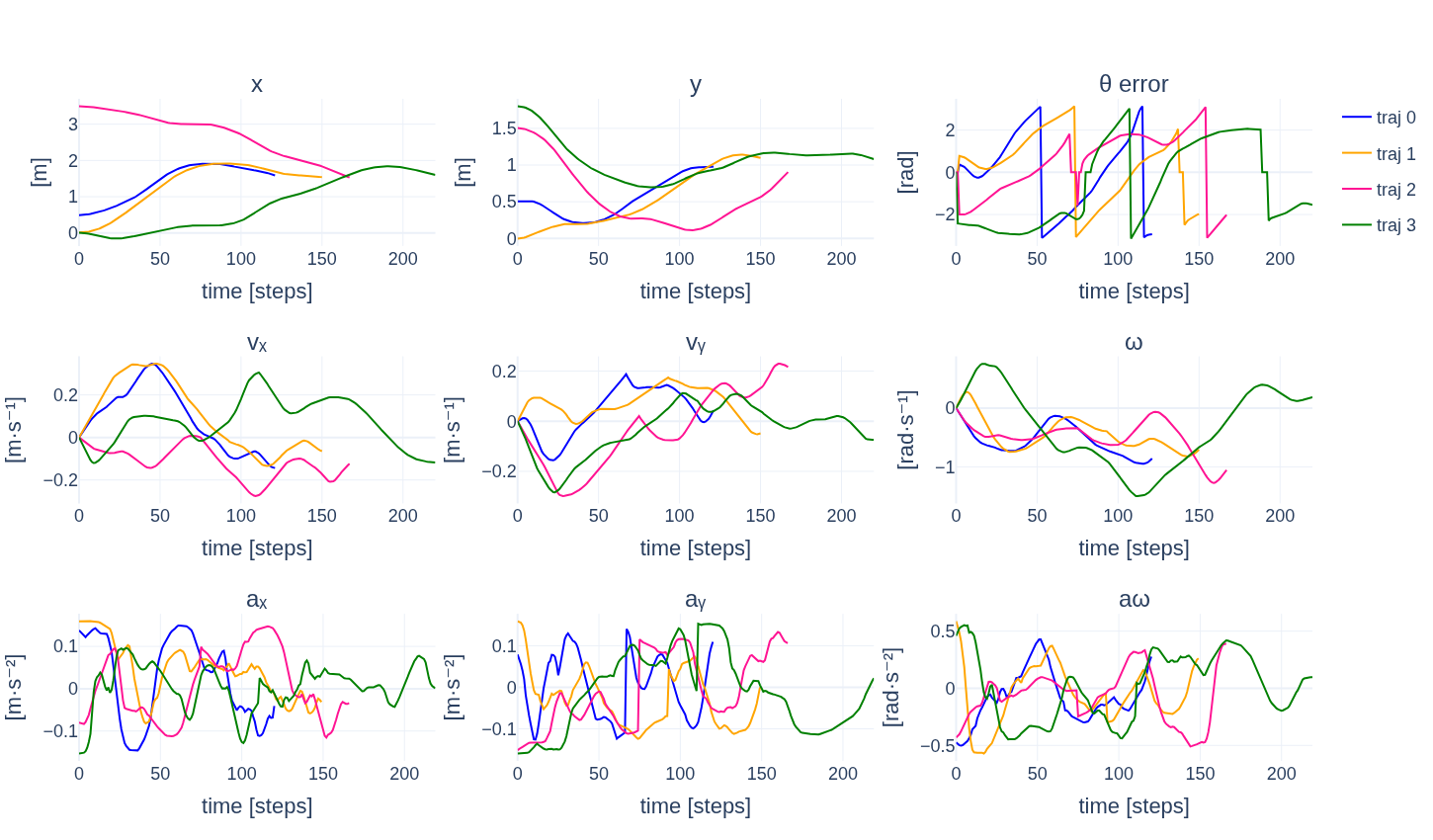}
    \caption{State and control history plots for the four nominal trajectories using the RA policy.}
    \label{fig:aara_states}
\end{figure}

\begin{figure} [hbt!]
    \centering
    \includegraphics[width=\linewidth]{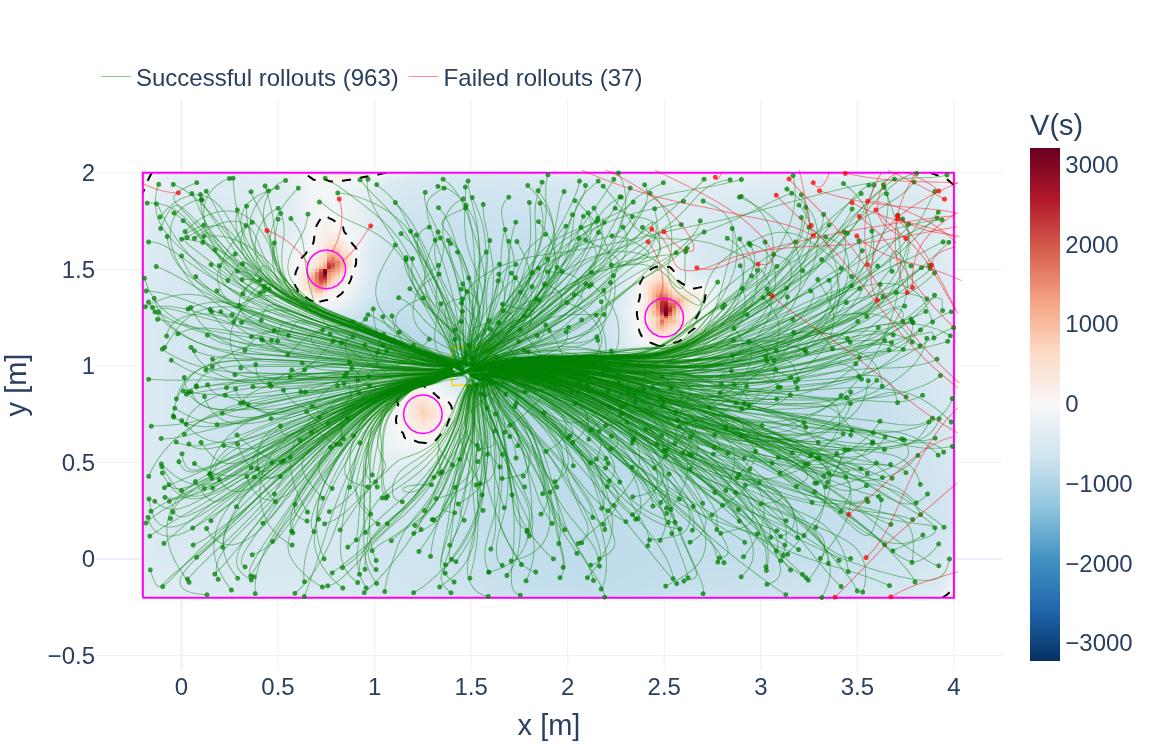}
    \caption{Rollout trajectories from 1000 random IC's with a 96.3\% success rate.}
    \label{fig:random_ic}
\end{figure}

We also demonstrate some of the generalization capability of R3L in the following experiment. We generate simulation rollouts from 1000 random IC's, ensuring that if an IC is close to the boundary of the environment its velocity is not pointing at the wall. Unlike the results from Figure \ref{fig:aara_c_traj} where the initial states other than position were zero, the trajectories in Figure \ref{fig:random_ic} have initial velocities and rotations selected at random from within 50\% of their respective state bounds. Of all 1000 trajectories, 963 were successful, 37 were failures and 0 were unfinished. This led to a success rate of 96.3\% and we can see that most of the failures occurred from states close to the upper-right boundary of the environment, where training support may have been limited. 

\begin{figure}[hbt!]
    \centering
    \includegraphics[width=\linewidth]{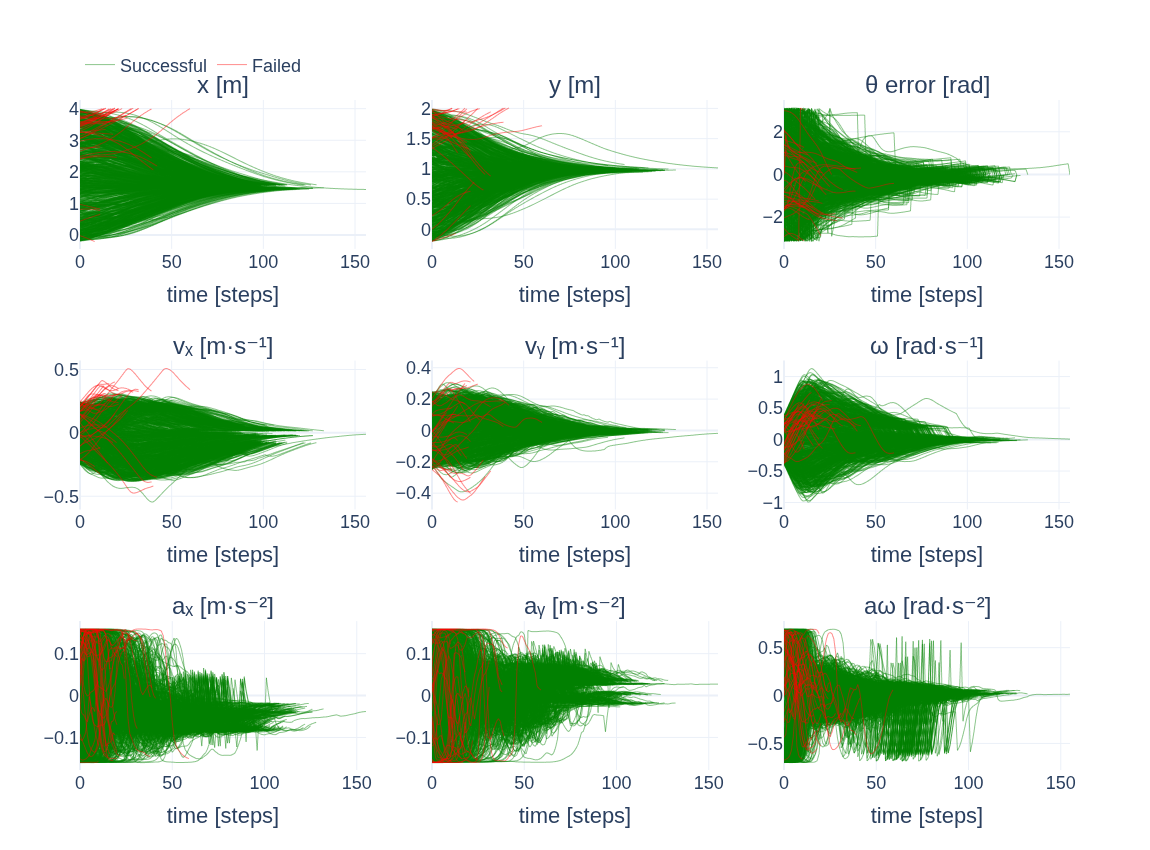}
    \caption{State and control histories for the 1000 random IC rollouts.}
    \label{fig:random_ic_states}
\end{figure}

Figure \ref{fig:random_ic_states} displays the control and state histories for all of the rollouts with the green trajectories denoting the successful and red denoting the failed. 

\section{SAC Policy with No Constraint} \label{app: no_constraint}

\begin{figure}[hbt!]
    \centering
    \includegraphics[width=\linewidth]{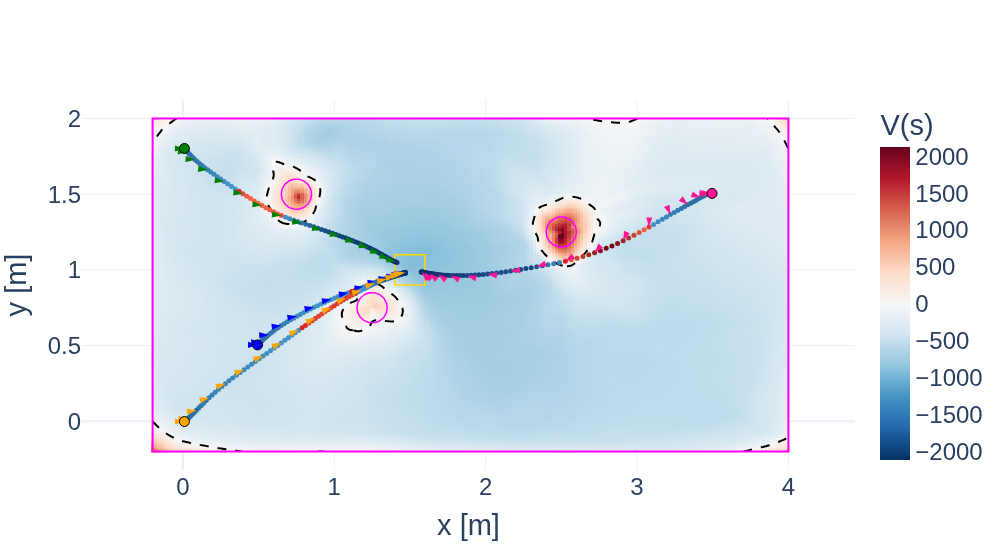}
    \caption{Four norminal trajectories controlled by a regular SAC policy for comparison to R3L.}
    \label{fig:no_constraint_traj}
\end{figure}

\begin{figure}[hbt!]
    \centering
    \includegraphics[width=\linewidth]{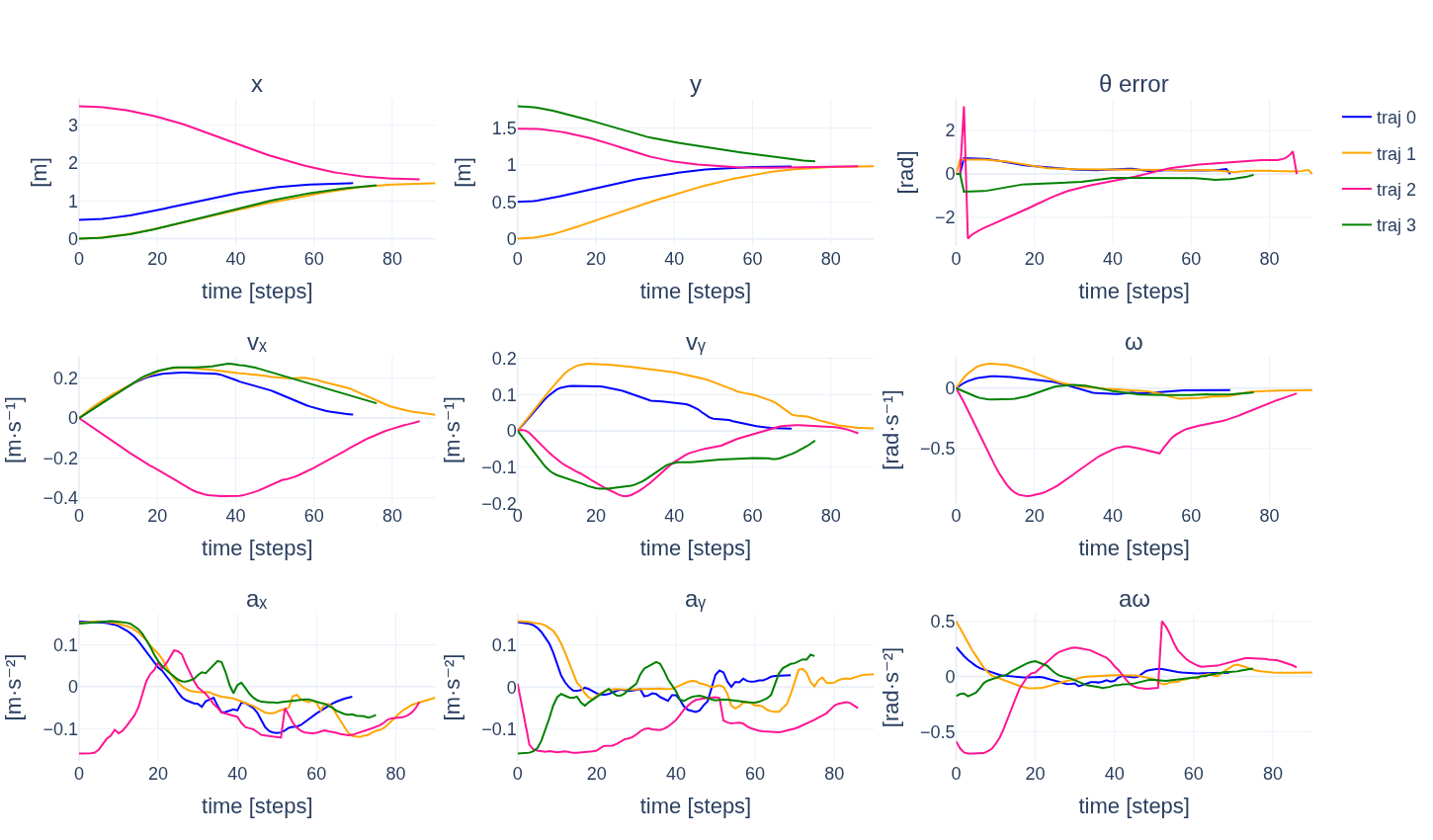}
    \caption{State and control history plots for the SAC policy, demonstrating high optimality.}
    \label{fig:no_constraint_states}
\end{figure}

Here we present the trajectory and the state and control history plots for the SAC policy trained without any safety constraints. We show that the performance of R3L as seen in Figures \ref{fig:aara_c_traj} and \ref{fig:aara_c_states}, are comparable to the optimal performance policy learned without any safety constraints. Figure \ref{fig:no_constraint_traj} shows the same 4 nominal test trajectories which follow almost the same path as the R3L trajectories. Being that this SAC policy is concerned with only performance, we expect this to be the closest optimal policy for fair comparison. However, we see that along 3 of the 4 trajectories, according to the RA Q-value the trajectories enter regions where the safety value is greater than one, thereby violating the safety constraint. It is evident as well in Figure \ref{fig:no_constraint_states} that although the R3L trajectories regulate quite well, the SAC policy is able to better regulate the $\theta$ states, although with enough tuning we believe this can be alleviated. 

\end{document}